%% file: main.tex
\documentclass[10pt,a4paper,twocolumn]{article}
\usepackage[a4paper,margin=0.8in]{geometry}
\usepackage{fontspec}

\IfFontExistsTF{texgyretermes-regular.otf}{%
  \setmainfont{texgyretermes}[Extension=.otf,
    UprightFont=*-regular,BoldFont=*-bold,ItalicFont=*-italic,BoldItalicFont=*-bolditalic]%
}{\IfFontExistsTF{TeX Gyre Termes}{\setmainfont{TeX Gyre Termes}}{%
  \IfFileExists{/usr/share/fonts/opentype/urw-base35/NimbusRoman-Regular.otf}{%
    \setmainfont{NimbusRoman}[
      Path=/usr/share/fonts/opentype/urw-base35/,Extension=.otf,
      UprightFont=*-Regular,BoldFont=*-Bold,ItalicFont=*-Italic,BoldItalicFont=*-BoldItalic
    ]%
  }{\IfFontExistsTF{Nimbus Roman}{\setmainfont{Nimbus Roman}}{}}%
}}
\IfFontExistsTF{texgyrecursor-regular.otf}{%
  \setmonofont{texgyrecursor}[Extension=.otf,
    UprightFont=*-regular,BoldFont=*-bold,ItalicFont=*-italic,BoldItalicFont=*-bolditalic]%
}{\IfFontExistsTF{TeX Gyre Cursor}{\setmonofont{TeX Gyre Cursor}}{%
  \IfFontExistsTF{DejaVu Sans Mono}{\setmonofont{DejaVu Sans Mono}}{\setmonofont{Menlo}}%
}}
\usepackage{microtype}
\usepackage{graphicx}
\usepackage{amsmath}
\usepackage{unicode-math}
\usepackage{booktabs}
\usepackage{caption}
\usepackage{float}
\usepackage{listings}
\usepackage{titlesec}
\usepackage[numbers,sort&compress]{natbib}
\usepackage{xcolor}
\usepackage{tikz}
\usepackage{xurl}
\usepackage[colorlinks=true,linkcolor=blue!50!black,citecolor=blue!50!black,urlcolor=blue!50!black]{hyperref}
\hypersetup{
  pdftitle={AdMuse Video: A Video Agent for End-to-End Advertising Video Production},
  pdfsubject={Agentic system for end-to-end advertising video generation and editing using reusable marketing skills, a declarative multi-shot canvas, and reference-guided replication.},
  pdfkeywords={video agent, ai video generation, ai video editing, video reverse engineering, ai advertising, agent skills}
}
\titlespacing*{\section}{0pt}{9pt plus 2pt}{4pt}
\titlespacing*{\subsection}{0pt}{8pt plus 2pt}{3pt}
\lstdefinestyle{canvas}{
  language=Python,basicstyle=\ttfamily\scriptsize,
  keywordstyle=\color{blue!45!black}\bfseries,stringstyle=\color{brown!85!black},commentstyle=\color{black!55},
  breaklines=true,columns=fullflexible,keepspaces=true,showstringspaces=false,
  frame=single,rulecolor=\color{black!15},backgroundcolor=\color{black!3}
}
\input{title}
\begin{document}
\twocolumn[{%
\AdMuseTitleBanner
\vspace{7pt}
\begin{minipage}{\textwidth}
  {\large\bfseries Abstract\par}
  \smallskip
  \small\noindent\input{sections/abstract}
  \vspace{9pt}\par
  \centering
  \captionsetup{type=figure}
  \includegraphics[width=\linewidth]{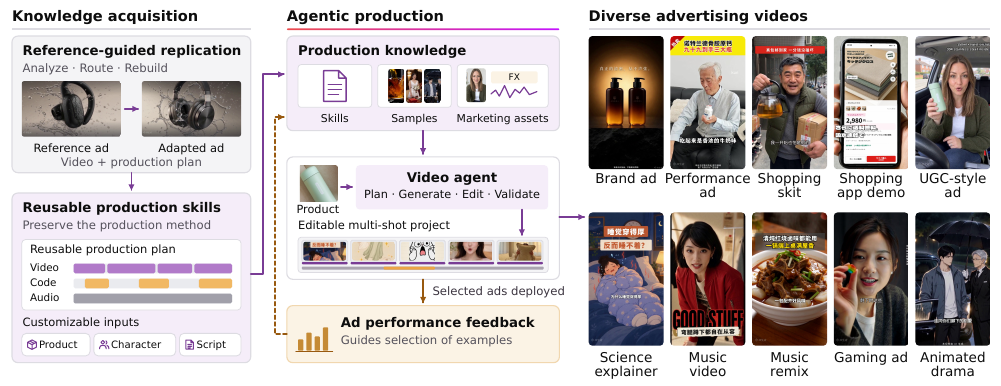}
  \caption{\textbf{Overview of AdMuse Video.} AdMuse Video learns marketing skills and creative examples from real-world marketing videos to automate advertising video production across diverse creative categories.}
  \label{fig:teaser}
\end{minipage}
\vspace{7pt}
}]
\input{sections/introduction}
\input{sections/infrastructure}
\input{sections/evaluation}

\input{sections/related}
\input{sections/conclusion}

\clearpage
\bibliographystyle{plainnat}
\bibliography{refs}

\clearpage
\onecolumn
\appendix
\setlength{\intextsep}{7pt plus 2pt minus 2pt}
\input{sections/appendix}
\end{document}

%% file: title.tex
\usetikzlibrary{svg.path}

\IfFontExistsTF{texgyreheros-regular.otf}{%
  \newfontfamily\AdMuseTitleFont{texgyreheros}[Extension=.otf,
    UprightFont=*-regular,BoldFont=*-bold]%
}{\newfontfamily\AdMuseTitleFont{DejaVu Sans}}
\definecolor{admuseInk}{HTML}{19131F}
\definecolor{admuseSubtitle}{HTML}{302939}
\definecolor{admuseRed}{HTML}{ED4C4E}
\definecolor{admusePurple}{HTML}{C413FF}
\definecolor{admuseBannerStart}{HTML}{FFF3F1}
\definecolor{admuseBannerMiddle}{HTML}{FFF9FA}
\definecolor{admuseBannerEnd}{HTML}{F6ECFF}
\definecolor{admuseLink}{HTML}{514B57}
\definecolor{admuseDivider}{HTML}{C6B9C9}
\definecolor{projectViolet}{HTML}{7451C6}
\definecolor{huggingFaceYellow}{HTML}{FFD55A}
\definecolor{huggingFaceOutline}{HTML}{D9A32B}
\definecolor{huggingFaceInk}{HTML}{594018}

\pgfdeclarehorizontalshading{admuseBanner}{190bp}{%
  color(0bp)=(admuseBannerStart); color(436.24bp)=(admuseBannerMiddle);
  color(872.48bp)=(admuseBannerEnd); color(957.6bp)=(admuseBannerEnd)}
\pgfdeclarehorizontalshading{admuseAccent}{2bp}{%
  color(0bp)=(admuseRed); color(532bp)=(admusePurple)}

\newlength{\AdMuseTitleUnit}
\newsavebox{\AdMuseTitleLinkRow}
\newsavebox{\AdMuseAuthorBlock}
\newcommand{\AdMuseTitleSize}[1]{%
  \fontsize{#1\AdMuseTitleUnit}{\dimexpr#1\AdMuseTitleUnit*6/5\relax}\selectfont}
\newcommand{\AdMuseCorresponding}{\textsuperscript{\textdagger}}
\newcommand{\AdMuseTitleAuthors}{%
  \rmfamily\AdMuseTitleSize{9.5}\color{admuseLink}%
  \begin{tabular}{@{}c@{}}
    Yuang Zhang\enspace Haoran Wang\enspace Junqi Cheng\enspace Tianyi Wang\AdMuseCorresponding
    \enspace Rong Wang\enspace Lingxiao Lu\enspace Zeyu Chen \\[1.5\AdMuseTitleUnit]
    Jiaxi Gu\enspace Qiyao Wang\enspace Chunhao Tian\enspace Hongyi Yang\enspace
    Zixun Zhan\enspace Yihang Li\enspace Qinglin Lu\AdMuseCorresponding \\[3\AdMuseTitleUnit]
    Tencent \\
    {\AdMuseTitleSize{8}\AdMuseCorresponding\,Corresponding authors}
  \end{tabular}%
}

\newcommand{\AdMuseSymbol}[1]{%
  \includegraphics[viewport=0 0 126 126,clip,width=#1]{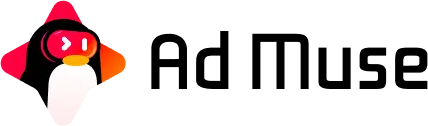}%
}
\newcommand{\AdMuseProjectIcon}{%
  \begin{tikzpicture}[x=1pt,y=1pt]
    \fill[projectViolet] (0,0) circle[radius=5.5pt];
    \draw[white,line width=.85pt] (0,0) ellipse[x radius=2.45pt,y radius=5.5pt]
      (-5.5,0) -- (5.5,0);
    \draw[projectViolet,line width=1pt] (0,0) circle[radius=5.5pt];
  \end{tikzpicture}%
}
\newcommand{\AdMuseGitHubIcon}{%
  \tikz[yscale=-1]
    \fill svg {M12 0C5.37 0 0 5.37 0 12c0 5.3 3.44 9.8 8.21 11.39
      .6 .11 .82 -.26 .82 -.58v-2.23c-3.34 .73 -4.04 -1.42 -4.04 -1.42
      -.55 -1.39 -1.33 -1.76 -1.33 -1.76-1.09 -.74 .08 -.73 .08 -.73
      1.21 .09 1.84 1.24 1.84 1.24 1.07 1.83 2.81 1.3 3.49 .99
      .11 -.78 .42 -1.3 .76 -1.6-2.67 -.3 -5.47 -1.33 -5.47 -5.93
      0 -1.31 .47 -2.38 1.24 -3.22-.12 -.3 -.54 -1.52 .12 -3.17
      0 0 1.01 -.32 3.3 1.23a11.5 11.5 0 0 1 6 0c2.29 -1.55 3.3 -1.23 3.3 -1.23
      .66 1.65 .24 2.87 .12 3.17 .77 .84 1.24 1.91 1.24 3.22
      0 4.61 -2.81 5.62 -5.49 5.92 .43 .37 .81 1.1 .81 2.22v3.29
      c0 .32 .22 .69 .82 .57C20.56 21.8 24 17.3 24 12 24 5.37 18.63 0 12 0Z};%
}
\newcommand{\AdMuseHuggingFaceIcon}{%
  \begin{tikzpicture}[x=1pt,y=1pt,yscale=-1,line cap=round,line join=round]
    \filldraw[fill=huggingFaceYellow,draw=huggingFaceOutline,line width=.45pt]
      (6.6,6) circle[radius=5.7pt];
    \draw[huggingFaceInk,line width=.75pt]
      svg {M3.1 4.8q.9 -1.3 1.8 0M8.2 4.8q.9 -1.3 1.8 0};
    \fill[huggingFaceInk] svg {M4.8 6.8Q6.6 9.7 8.4 6.8Z};
    \filldraw[fill=huggingFaceYellow,draw=huggingFaceOutline,line width=.5pt]
      svg {M1.3 11.5Q-.8 9.3 .2 8.3q.6 -.6 1.8 .7L2 7.6q.3 -.7 .8 .2l.5 1.2
        .2 -1q.4 -.5 .7 .5l.2 1.1q1.6 1.7 .2 2.6Z
        M11.9 11.5q2.1 -2.2 1.1 -3.2-.6 -.6 -1.8 .7V7.6q-.3 -.7 -.8 .2l-.5 1.2
        -.2 -1q-.4 -.5 -.7 .5l-.2 1.1q-1.6 1.7 -.2 2.6Z};
  \end{tikzpicture}%
}
\newlength{\AdMuseLinkCapHeight}
\newcommand{\AdMuseLinkMark}[2][0bp]{%
  \raisebox{\dimexpr(\AdMuseLinkCapHeight-\height+\depth)/2+#1\relax}{#2}%
}
\newcommand{\AdMuseTitleLink}[4][0bp]{%
  \href{#2}{\XeTeXLinkBox{%
    \AdMuseLinkMark[#1]{\resizebox{8.5bp}{!}{#3}}%
    \kern 3bp #4}}%
}
\newcommand{\AdMuseTitleDivider}{%
  \kern 10bp
  \AdMuseLinkMark{\tikz\fill[admuseDivider] circle[radius=.875bp];}%
  \kern 10bp
}
\newcommand{\AdMuseTitleLinks}{%
  \begingroup
  \small
  \settoheight{\AdMuseLinkCapHeight}{H}%
  \hypersetup{urlcolor=admuseLink}%
  \AdMuseTitleLink{https://tencent.github.io/Admuse/}
    {\AdMuseProjectIcon}{Website}%
  \hspace{1.4em}%
  \AdMuseTitleLink{https://github.com/Tencent/Admuse}
    {\AdMuseGitHubIcon}{GitHub}%
  \hspace{1.4em}%
  \AdMuseTitleLink{https://huggingface.co/rakowang089/AdMuse-Video}
    {\AdMuseHuggingFaceIcon}{Hugging Face}%
  \hspace{1.4em}%
  \AdMuseTitleLink[-.6bp]{https://admuse.qq.com/}
    {\AdMuseSymbol{12pt}}{AdMuse}%
  \endgroup
}

\newcommand{\AdMuseTitleBanner}{%
  \begingroup
  \setlength{\AdMuseTitleUnit}{\dimexpr\linewidth/532\relax}%
  \sbox{\AdMuseAuthorBlock}{\AdMuseTitleAuthors}%
  \sbox{\AdMuseTitleLinkRow}{\AdMuseTitleFont\mdseries\fontsize{9bp}{11bp}\selectfont\AdMuseTitleLinks}%
  \vspace*{\dimexpr29\AdMuseTitleUnit-1in-\voffset-\topmargin-\headheight-\headsep\relax}%
  \noindent
  \begin{tikzpicture}[x=\AdMuseTitleUnit,y=-\AdMuseTitleUnit,inner sep=0pt,outer sep=0pt]
    \path[use as bounding box] (0,0) rectangle (532,190);
    \begin{scope}
      \clip[rounded corners=8.5\AdMuseTitleUnit] (0,0) rectangle (532,190);
      \begin{scope}[shift={(-425.6,190)},cm={1,0,2.24,1,(0,0)}]
        \node[anchor=south west,transform shape] at (0,0) {%
          \resizebox{957.6\AdMuseTitleUnit}{!}{\pgfuseshading{admuseBanner}}};
      \end{scope}
      \foreach \cx/\cy/\tint in {596/-60/admusePurple,-64/250/admuseRed} {
        \foreach \rx/\ry in {90/55,110/75,130/95,150/115,170/135} {
          \draw[\tint,opacity=.075,line width=.65\AdMuseTitleUnit,rotate around={40:(\cx,\cy)}]
            (\cx,\cy) ellipse[x radius=\rx\AdMuseTitleUnit,y radius=\ry\AdMuseTitleUnit];
        }
      }
      \node[anchor=north west] at (0,0) {\resizebox{\linewidth}{!}{\pgfuseshading{admuseAccent}}};
    \end{scope}
    \begin{scope}[font=\AdMuseTitleFont\mdseries,text=admuseInk]
      \node[anchor=base] at (266,50) {%
        \raisebox{-5\AdMuseTitleUnit}{\AdMuseSymbol{33\AdMuseTitleUnit}}%
        \kern 7\AdMuseTitleUnit
        \AdMuseTitleSize{32}\bfseries\addfontfeatures{LetterSpace=-2}AdMuse Video};
      \node[anchor=base,text=admuseSubtitle] at (266,76) {%
        \AdMuseTitleSize{14}\bfseries A Video Agent for End-to-End Advertising Video Production};
      \node at (266,114) {\usebox{\AdMuseAuthorBlock}};
      \draw[admuseDivider,opacity=.62,line width=.45\AdMuseTitleUnit] (110,151) -- (422,151);
      \node[anchor=base] at (266,174) {\usebox{\AdMuseTitleLinkRow}};
    \end{scope}
  \end{tikzpicture}\par
  \endgroup
}

%% file: sections/abstract.tex
We present \textbf{AdMuse Video}, an agentic system for automated advertising video production. Given multimodal information about the promoted product, the system aims to generate a comprehensive creative narrative and a set of marketing assets, then compose them into an engaging advertising video. While existing video agents primarily focus on general-purpose video creation, we propose to learn from the collection of real-world advertisements and develop effective advertising practices as a library of marketing skills and creative examples, thus maximizing campaign performance via domain-specific knowledge. Equipped with this knowledge, the agent can effectively translate a creative concept into an executable and reusable project through a declarative canvas with multimedia components. Moreover, the agent can also draw inspiration from high-performing samples and adapt their creative skeleton to a target product, achieved through a novel reference-guided replication framework. To broadly evaluate the quality of the generated advertising videos, we construct a challenging benchmark named \textbf{AdMuse-Replica}, spanning 10 different creative categories across 14 marketing industries. Extensive experiments show that AdMuse Video outperforms general-purpose video creation baselines, receiving 62.3\% of the votes in a head-to-head human preference, and achieves a 2.6$\times$ speedup over general agentic frameworks.

%% file: sections/introduction.tex
\section{Introduction}
\label{sec:introduction}

Advertising videos are widely used in various marketing scenarios, ranging from brand promotion to direct-response advertising. Given multimodal information about the promoted product, we aim to convey its key selling points through an engaging creative narrative.

Due to the large variations in product characteristics, target audiences, and marketing objectives, advertising videos often exhibit diverse creative formats, each requiring distinct narrative structures. To this end, traditional production pipelines heavily rely on the expertise of marketing professionals and video editors, which makes each project costly and time-consuming to produce. In this work, we aim to automate advertising video production by leveraging effective advertising practices in a novel agentic system.

Recent agentic video generation methods~\cite{wu2025movieagent,xu2025filmagent} can plan and execute multi-shot structures, while related tools recover how existing videos were made. ReaVideo~\cite{reavideo} identifies whether each shot was filmed, AI-generated, or code-rendered and provides a per-shot remake plan. HyperFrames~\cite{heygenhyperframes} builds a video as a HTML project. OpenMotion~\cite{openmotion} provides an open-source agentic video studio for code-driven video creation and interactive editing, with support for reference-guided recreation. These methods transfer how a video is made, but not why it persuades. In advertising, turning a selling point into a convincing visual demonstration requires tacit knowledge that is embedded in successful ads and varies substantially across creative categories. How to perceive such prior and apply it to new products remains challenging.

\begin{figure*}[!t]
\centering
\includegraphics[width=\linewidth]{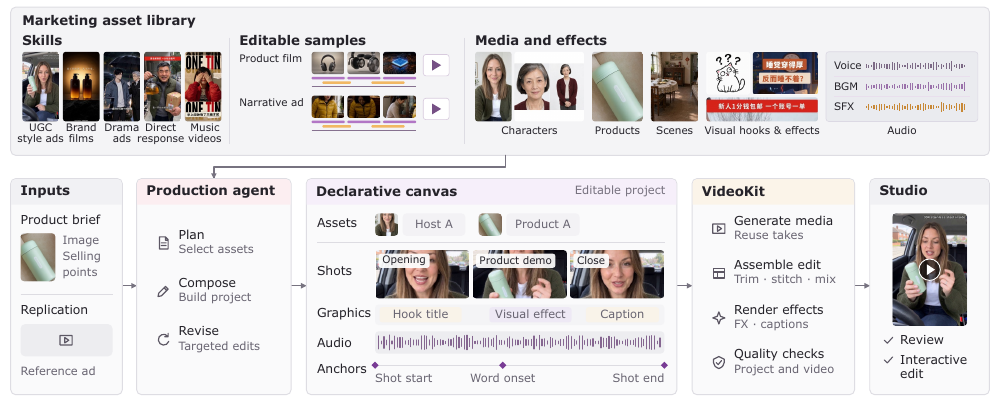}
\caption{\textbf{Production and validation in AdMuse Video.} The marketing asset library supplies skills, editable samples, media and effects. The agent writes a declarative canvas, which the VideoKit execution engine compiles, checks and renders. A reference ad can supply a new sample through replication.}
\label{fig:architecture}
\end{figure*}

In this work, we present \textbf{AdMuse Video}, an agentic system for automated advertising video production. The key to our method is a library of marketing skills and creative examples from real-world advertising practices, with performance data guiding their selection and refinement. Specifically, marketing skills describe reusable creative strategies and production procedures, while creative examples provide concrete implementations of these strategies in editable projects. Equipped with this knowledge, the agent can develop a creative narrative for the promoted product and generate the corresponding marketing assets. To accommodate the diverse production requirements of different creative categories, we further design a declarative canvas that represents an advertising video as a composition of multimedia components, including video footage, visual effects, and audio. This explicit structure lets the agent turn a creative concept into a reusable, executable project in which it can generate, edit, or replace each component independently.

While the marketing skills and creative examples facilitate the production of advertising videos with established creative strategies, novel advertising formats continuously emerge in real-world campaigns. To capture these emerging creative strategies, we further propose a reference-guided replication framework that adapts the creative skeleton of a high-performing advertisement to a target product. A major challenge lies in disentangling the underlying creative structure from product-specific content in a finished advertising video. To this end, we first decompose the reference advertisement into individual shots and analyze the production techniques associated with different multimedia components. We then selectively regenerate, edit, or reconstruct these components according to their production techniques and assemble them on the declarative canvas. In this way, the agent can preserve the narrative structure, visual composition, and editing rhythm of the reference while adapting its content to the target product. The reconstructed projects can further serve as creative examples and facilitate the continuous expansion of our marketing skill library.

To evaluate the capability of video agents in producing diverse advertising videos, we construct \textbf{AdMuse-Replica}, a challenging benchmark comprising 200 real-world advertisements spanning 10 creative categories across 14 industries. Given a reference advertisement and a target product, the benchmark evaluates how faithfully a video agent can transfer the creative strategies of the reference to the target product across five dimensions, including rhythm and cuts, style and lighting, framing and camera, text and graphics, and narrative and logic. Extensive human evaluations demonstrate that AdMuse Video consistently outperforms OpenMotion, ReaVideo, and HyperFrames across all five dimensions, receiving 62.3\% of valid first-choice votes in head-to-head comparison. Moreover, AdMuse Video achieves a \(2.6\times\) speedup over a general-purpose agentic framework in end-to-end advertising video production.

Our key contributions can be summarized as follows. (\emph{i}) We present \textbf{AdMuse Video}, an agentic system that leverages marketing skills and creative examples acquired from real-world advertisements to automate advertising video production across diverse creative categories. (\emph{ii}) We design a declarative canvas that enables the agent to translate creative concepts into executable and reusable projects through the composition of multimedia components. (\emph{iii}) We propose a reference-guided replication framework that transfers creative strategies across products and facilitates the continuous acquisition of advertising domain knowledge. (\emph{iv}) We construct \textbf{AdMuse-Replica}, a benchmark of 200 real-world advertisements covering 10 creative categories and 14 industries, to evaluate how faithfully video agents can transfer creative strategies to new products.

%% file: sections/infrastructure.tex
\section{System Design}
\label{sec:infrastructure}

Figure~\ref{fig:architecture} illustrates the end-to-end architecture of AdMuse Video. Given the product information or a reference advertisement, the system first dispatches a production agent to draw from the marketing asset library, \emph{i.e.} supplying reusable skills, high-performing samples, media, and visual effects, to plan the narrative in a declarative canvas. An execution engine, \emph{VideoKit}, then generates the required media, compiles the timeline, runs automated quality checks, and renders the final video for review and export. To enable users to edit the overall projects, we also provide a \emph{Studio}, an interactive video editing interface, for further refinement. In the remainder of this section, we detail the implementation for each component.

\subsection{Agent Runtime}
\label{sec:agent-runtime}

We follow the design in  Pi~\citep{pi2026agent} for the overall agent framework.  Specifically, each agent uses only four tools. It reads skill instructions and samples with \texttt{read}, creates and revises the Python canvas with \texttt{write} and \texttt{edit}, and invokes VideoKit through \texttt{bash}. This interface lets other agent runtimes use the same workspace and command-line tools without a dedicated video plugin or MCP server.

Moreover, we support two types of runtime in AdMuse Video. In an interactive session, users can depict a one-sentence creative request and iterate on the prompts. In automated production, an upstream system submits the product information and a router samples a skill by weight from the eligible set. Meanwhile, users can test and revise the skills and samples that the agent draws on during automated production in the Studio mode.

\subsection{Reusable Marketing Assets}
\label{sec:knowledge}

The marketing asset library organizes reusable production knowledge and media across skills, editable samples, character profiles, product and scene references, graphics, spoken voice, visual effects, sound effects, and background music (BGM). Together, these components supply ready-to-use creative structure, modular visual and audio building blocks, and reference media that the agent can retrieve.

A skill describes a production procedure tailored to an advertising format or selling strategy, such as opening a science explainer with a common misconception, explaining the underlying idea, and connecting it to the product. An editable sample provides a working declarative canvas and effect code that instantiates such a procedure, allowing the agent to swap elements like the illustration, copy, and speech cues on a reaction card while keeping its animation and placement, or adapt an existing project to a new product and script. Media and effects supply concrete assets, including character profiles, product and scene references, graphics, voices, visual effects, sound effects, and BGM.

Saving a good canvas as a sample preserves effective production choices, while reference replication can also reconstruct an ad into an editable sample (Section~\ref{sec:replication}). With human guidance, the agent can document recurring steps and variable inputs from samples as a skill, enabling the library to accumulate proven practices across videos.

We open-source marketing assets, including skills, editable sample projects, characters, BGM, and visual effects. The demo gallery on the project website shows finished advertisements and instructions so users and agents can start new projects from samples, customize inputs for a target product, or extend the library.

\subsection{Planning and the Declarative Canvas}
\label{sec:canvas}

The agent plans the story, shot sequence and production routes. It binds product information and reference images from input to reusable resources such as host profiles, text effects, caption styles and meme graphics. The canvas is a Python domain-specific language~\citep{fowler2010dsl} that describes keyed assets and cast members, ordered shot prompts, effects, sound layers and execution settings. Stable keys let multiple shots refer to the same character or asset. Each shot can assign dialogue to a specific speaker.

\noindent\textbf{Time binding.} Because the agent authors the canvas before media generation, exact word timings and cut points are not yet known. Rather than hardcoding timestamps, elements bind to symbolic anchors that the compiler resolves once it can measure the timing of the generated footage. An anchor is either a spoken phrase or a shot boundary.

A shot-relative anchor can place an opening title at the start of the first shot. When a take is replaced, the compiler resolves these anchors against the newly selected media.

\subsection{Execution and Timeline Compilation}
\label{sec:timeline}

\noindent\textbf{Media services.} We adopt four media services: image generation supplies visual references or image assets, video generation produces the video clips, text-to-speech (TTS) supplies optional narration, and automatic speech recognition (ASR) locates spoken words in generated footage for script checks and timing.

\noindent\textbf{Speech-driven clip duration.} Rather than assigning fixed durations to video clips, we determine the generation duration according to the intended speech content and pace. The agent can specify a target rate in characters per second (CPS). VideoKit can derive the requested clip length from the character count, target rate and planned playback speed.

\noindent\textbf{Take reuse.}
\label{sec:takes}
VideoKit manages generated images and video clips, reusing them whenever possible to preserve consistency across revisions and avoid redundant generation costs.

\noindent\textbf{Timeline compilation.} VideoKit aligns recognized speech with the script. It can trim leading and trailing silence and shorten long pauses within a line. The compiler maps words and cut points through trimming and speed changes to a shared timeline for video, graphics, subtitles and audio.

Generated cuts can differ from the requested times. When a word-triggered insert just after a cut, it can expose a few frames of the underlying shot. To avoid these flashes, VideoKit can snap B-roll boundaries to nearby detected cuts. Full-screen graphics can also be anchored to measured cuts.

\noindent\textbf{Automated quality check and local revision.}
\label{sec:checks}
Canvas checks validate references, effect parameters and request durations. If a line is too short or too long for the video generation model, our system will inform agent to combine or split shots.
Timeline checks layout collisions and flag awkward line breaks.
Output checks inspect video frame counts, dimensions, audio length and basic quality issue such as black screen. Each finding identifies the affected component and suggests how the agent can correct the problem~\citep{madaan2023selfrefine,shinn2023reflexion}.

\noindent\textbf{Rendering.} VideoKit manages the timeline and effect parameters. We use headless Chrome to render visual effects written as React components. We use FFmpeg to composite the resulting graphics over the video, mix the audio, and encode the final ad.

\subsection{Reference-Guided Video Replication}
\label{sec:replication}

\begin{figure*}[!t]
\centering
\includegraphics[width=\linewidth]{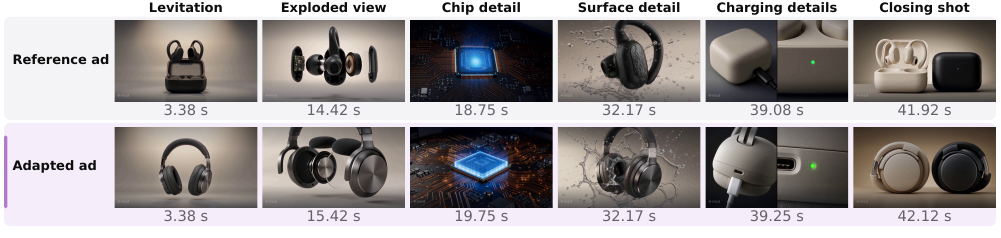}
\caption{\textbf{Product adaptation using reference-guided video replication.} An earbud ad supplies the visual sequence for a new over-ear headphone ad. Each column aligns the same visual event, with timestamps measured in its own video.}
\label{fig:adaptation}
\end{figure*}

\begin{figure}[!t]
\centering
\includegraphics[width=\columnwidth]{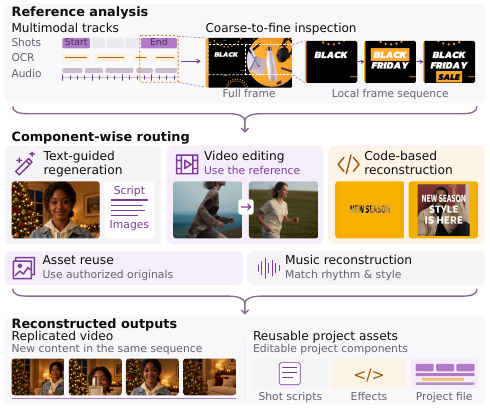}
\caption{\textbf{Reference-guided video replication for product adaptation.} The agent first analyzes the reference video through shot, text, and audio tracks. It then reconstructs individual components through five production routes. The reconstructed components are assembled into an adapted video and an editable project with reusable shot scripts and visual effects.}
\label{fig:reconstruction}
\end{figure}

To capture emerging ad formats without manual authoring, reference-guided replication transfers a reference ad's creative structure to a target product. This structure comprises shot progression, visual treatment, graphics, and sound. Figure~\ref{fig:adaptation} shows an example of adapting an earbud ad into an over-ear headphone spot. Rather than editing pixels end-to-end, the agent recovers the production behind the reference and reconstructs video generation prompts, overlays, and audio as separate editable components on the canvas (Figure~\ref{fig:reconstruction}).

\noindent\textbf{Multimodal analysis.} Starting from a shot-level breakdown by ReaVideo~\citep{reavideo}, the system aligns cut intervals and OCR detections with speech timestamps and audio features. The agent inspects each full frame for scene context and consecutive local frames to recover actions, camera motion, and graphic lifecycles, distinguishing overlays, dialogue captions, and in-scene text (e.g., packaging lettering) as well as on-camera versus narrated speech.

\noindent\textbf{Component-wise routing.} For each shot, the agent assigns a validated routing plan for the main picture, overlays, and speech mode across five routes: \emph{text-guided regeneration} from a target script and shared image references for new actions; \emph{reference-conditioned editing} to preserve source camera motion, blocking, or beat-synced action when replacing subjects or scenes; \emph{code-based reconstruction} for typography, interfaces, mask reveals, and coordinated graphic motion; \emph{asset reuse} for authorized original footage; and \emph{music reconstruction} generating an instrumental track matched to the reference style, tempo, and mix levels.

\noindent\textbf{Target scripting and assembly.} Once routed, the agent scripts each execution unit with shared cast, product, and scene references, optionally merging compatible adjacent shots into one generation request while keeping distinct cut boundaries. For generated and edited clips, it compares reference and output frames to select intervals at the original playback speed, rounding cut boundaries to absolute output frames before computing per-shot frame budgets to prevent timing drift. All components are then placed on the canvas and verified for frame coverage prior to rendering.

\begin{figure*}[!t]
\centering
\includegraphics[width=\linewidth]{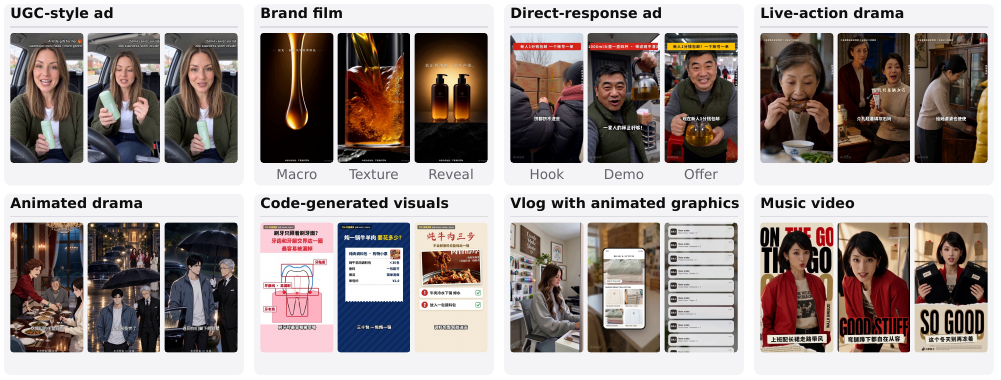}
\caption{\textbf{Advertising videos produced by AdMuse Video.} The eight examples cover handheld UGC-style ads, brand films, direct-response ads, live-action and animated drama, programmatic video, hybrid video and music video. Each group shows frames from one video in playback order.}
\label{fig:creator}
\end{figure*}

\begin{figure*}[!t]
\centering
\includegraphics[width=\linewidth]{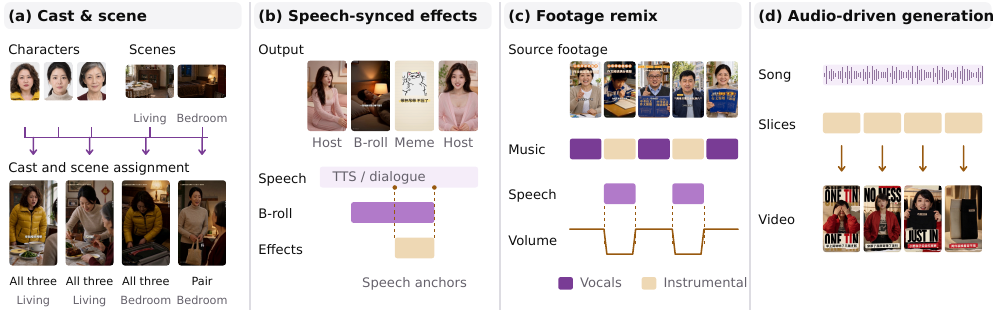}
\caption{\textbf{Production mechanisms for diverse advertising videos.} (a) Shared character and scene references maintain consistency across shots. (b) Speech cues synchronize B-roll and code-based effects. (c) Existing footage is recut to a new song, retaining selected lines of speech. (d) Audio segments drive the generation of new shots. Track lengths are schematic.}
\label{fig:composition}
\end{figure*}

\subsection{Production Capabilities}
\label{sec:capabilities}

VideoKit supports compositions combining generated footage, code-rendered scenes, still images, voice- or audio-driven shots, B-roll, and overlays. Figures~\ref{fig:creator} and~\ref{fig:composition} illustrate the diversity of supported creative formats and composition mechanisms.

%% file: sections/evaluation.tex
\section{Evaluation}
\label{sec:evaluation}
\label{sec:performance}

We evaluate AdMuse Video in two comparative studies—a comparison against an agent baseline for ad production and a study of reference-ad replication—followed by a breakdown of production time across large-scale sessions, skill groups, and execution stages to illustrate how time is spent during production.

\subsection{Agent Baseline Comparison}
\label{sec:naive-agent}

\noindent\textbf{Setup.} We construct an evaluation set of 140 ad-production tasks by randomly sampling 10 product briefs—each specifying a product's reference images and key selling points—from each of 14 advertising skills, and run both systems on every task. Both systems use DeepSeek-V4.1-Flash-1017~\citep{deepseek2026v41,deepseek2026flash1017} with the same four tools. The Pi Agent 1.8.0 baseline~\citep{pi2026agent} receives API documentation and the corresponding skill instructions without VideoKit and marketing assets. Each task runs in an independent session, and all are given a 60-minute timeout per task.

\noindent\textbf{Protocol.} We record delivery of a playable final video and the elapsed time from request start to that first video delivery. We use Gemini 4 Hydrogen to score each anonymized ad independently on five dimensions from 1 to 5. We provide the video with audio, the brief, product references and time-stamped transcripts.

\noindent\textbf{Delivery and production time.}
AdMuse Video delivered all 140 ads (100\%), compared with 131 (93.6\%) for Pi. Of the nine Pi runs that missed the 60-minute deadline, five rendered a draft but continued revising until timeout. The other four were detoured by faulty client code. On 130 timed pairs with playable outputs from both systems, median time to first video delivery was 14.5 minutes for AdMuse Video and 37.4 minutes for Pi, a 61.2\% reduction. AdMuse Video was faster on 126 pairs (96.9\%). AdMuse Video reduces production overhead by avoiding repeatedly writing and debugging API requests, assembly and effects.

\noindent\textbf{Finished-ad quality.}
AdMuse Video scored higher across all five dimensions (Table~\ref{tab:naive-agent}). The largest gain was in pacing and engagement (+0.48), followed by advertising content (+0.28).

\begin{table}[t]
\captionsetup{justification=justified, singlelinecheck=false}
  \centering
  \caption{\textbf{Comparison with the Pi Agent baseline.} Playable-ad delivery, production time, and blind-rated finished-ad quality. Delivery covers 140 tasks. Blind ratings (1--5) use pairs with valid scores from both systems: 130 pairs for the first four dimensions, and 124 complete pairs for audio sync and overall quality.}
  \label{tab:naive-agent}
  \footnotesize
  \setlength{\tabcolsep}{4pt}
  \begin{tabular}{@{}lrrr@{}}
    \toprule
    Metric & Pi Agent & AdMuse & Difference \\
    \midrule
    Playable delivery rate & 93.6\% & \textbf{100\%} & +6.4 pp \\
    Median time to first delivery (min) & 37.4 & \textbf{14.5} & $-22.9$ \\
    \midrule
    Visual quality & 3.39 & \textbf{3.44} & +0.05 \\
    Visual design & 3.20 & \textbf{3.44} & +0.24 \\
    Advertising content & 3.40 & \textbf{3.68} & +0.28 \\
    Pacing and engagement & 3.39 & \textbf{3.88} & +0.48 \\
    Audio and synchronization & 3.80 & \textbf{4.02} & +0.22 \\
    Overall quality & 3.45 & \textbf{3.71} & +0.26 \\
    \bottomrule
  \end{tabular}
\end{table}

\subsection{Reference Ad Replication}
\label{sec:adreplica200}

Beyond producing ads from product briefs, a core capability of AdMuse Video is transferring the creative structure of a high-performing reference ad—such as its shot progression, pacing, visual treatment, and graphics—to a different target product. Evaluating this capability requires testing whether the system can disentangle reusable creative structure from reference-specific content and adapt it faithfully to new products. To this end, we construct \textbf{AdMuse-Replica}, a benchmark dataset of 200 publicly accessible reference advertisements.

\begin{figure*}[!t]
\centering
\includegraphics[width=\linewidth]{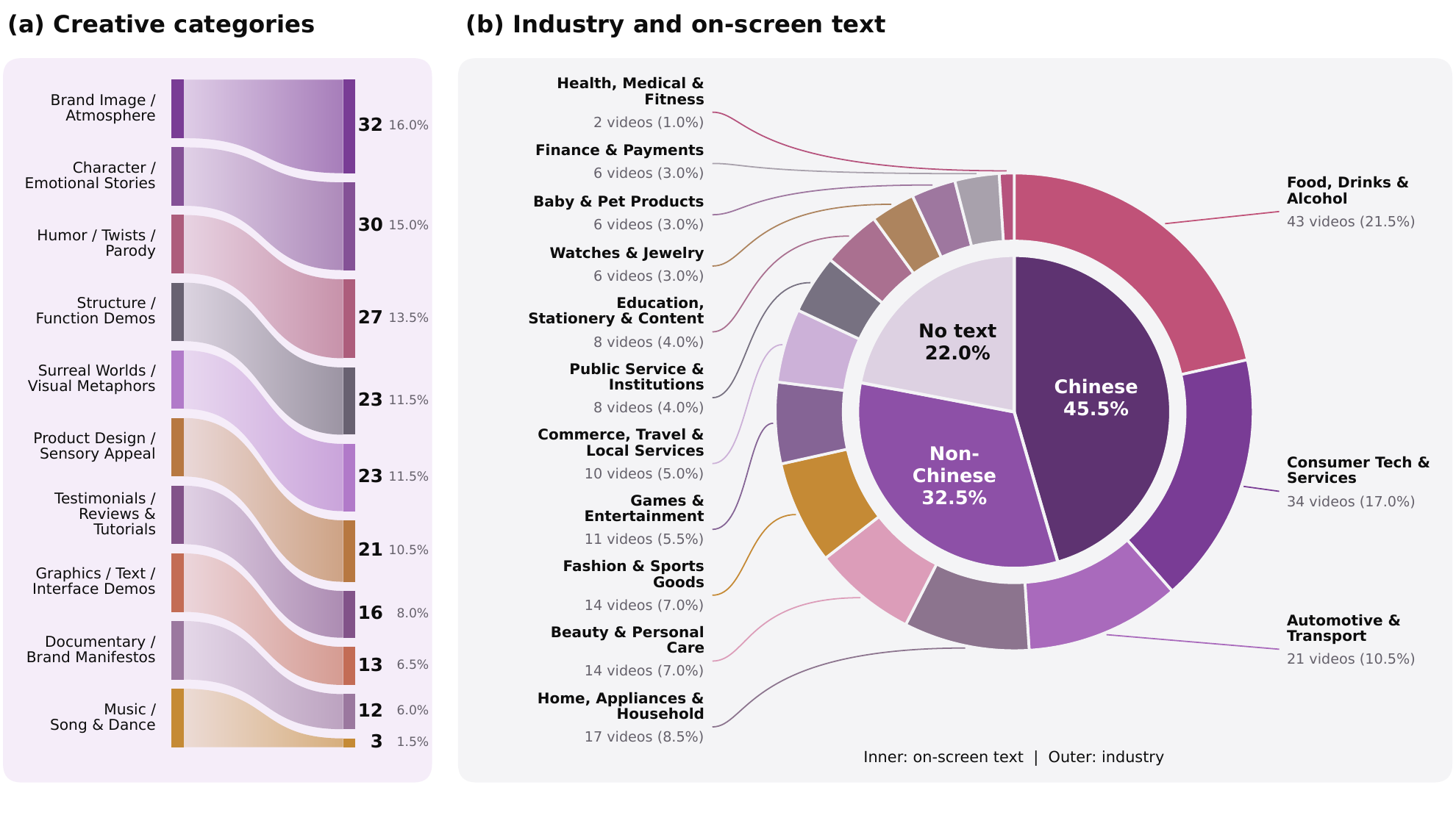}
\caption{\textbf{Distribution of reference videos in AdMuse-Replica.} (a) Video count by creative category. (b) Industry (outer ring) and language of on-screen text (inner circle).}
\label{fig:adreplica200}
\end{figure*}

\begin{figure*}[!t]
\centering
\includegraphics[width=\linewidth]{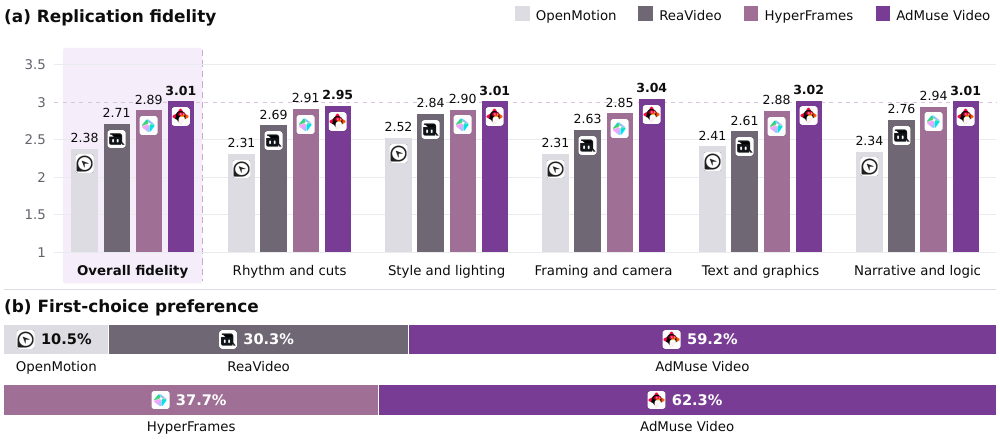}
\caption{\textbf{Human evaluation of reference-guided replication.} (a) Mean opinion scores (1--5) across five dimensions and overall. (b) First-choice preference among OpenMotion, ReaVideo and AdMuse Video, and (c) a head-to-head comparison with HyperFrames.}
\label{fig:comparison}
\end{figure*}

\noindent\textbf{Dataset.} We construct AdMuse-Replica, a dataset of 200 reference ads ranging from 15 to 175 seconds, covering diverse formats including brand films, CGI spots, product demonstrations, and creator-led recommendations. Each entry corresponds to an uploaded video; separate uploads of the same advertisement are treated as distinct entries.

Figure~\ref{fig:adreplica200} shows the distribution of our dataset. We annotate each video with one of ten creative categories and one of fourteen industry labels. Creative categories describe the dominant approach used to communicate the advertisement, while industry labels capture its market context. We also annotate the language of on-screen text separately. In data collection, we prioritize broad coverage of creative categories, while using industry labels to assess coverage across different production contexts.

\noindent\textbf{Metrics and protocol.}
The study comprises 179 assessments by 18 raters across 134 reference ads. We compared replicas from OpenMotion~\cite{openmotion}, ReaVideo~\cite{reavideo}, HyperFrames (the \texttt{reverse-any-video} skill)~\cite{heygenhyperframes} and AdMuse Video with the reference.
Reviewers compared anonymized replicas against their references in randomized order, allowing changes in brand, setting and cast. They rated replication fidelity from 1 to 5 (3 indicating rough alignment) across five dimensions: rhythm and cuts, style and lighting, framing and camera, text and graphics, and narrative and logic.

\noindent\textbf{Results.}
AdMuse Video achieved the highest overall score (3.01), followed by HyperFrames (2.89), ReaVideo (2.71), and OpenMotion (2.38). Its largest gains over ReaVideo were in \emph{text and graphics} and \emph{framing and camera} (+0.41 each), reflecting advantage of our component-wise routing coupled with frame-budgeted cut alignment on the declarative canvas to preserve shot pacing and narrative flow. AdMuse Video earned 90 of 152 first-choice votes (59.2\%) against ReaVideo (46) and OpenMotion (16), and 62.3\% of votes in the head-to-head comparison with HyperFrames. Figure~\ref{fig:comparison} summarizes the results, with three shot-by-shot examples in Appendix~\ref{sec:replica-cases}.

\subsection{Production Efficiency}
\label{sec:production-efficiency}

To illustrate how end-to-end production time is distributed in practice, we examine latency across overall sessions, skill groups, and execution stages. Across 30,000 automated sessions, median time to first delivery was 17.3 minutes, with a median video duration of 65.5 seconds among sessions with recorded durations. For a skill-level analysis, we sampled 20 sessions from 18 skills (360 videos). This sample had a median video duration of 64.4 seconds and a median time to delivery of 17.3 minutes. 312 videos (86.7\%) were delivered within 30 minutes.

\begin{figure}[t]
  \centering
  \includegraphics[width=\linewidth]{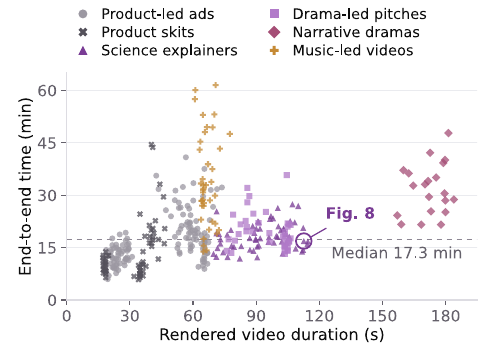}
  \caption{\textbf{End-to-end video production time.} Each point represents one of 360 completed videos sampled across 18 skills and grouped by skill group. The dashed line marks the sample median. The circled point is the science explainer in Figure~\ref{fig:execution}.}
  \label{fig:production-efficiency}
\end{figure}

\begin{figure}[!t]
\captionsetup{justification=justified, singlelinecheck=false}
\centering
\includegraphics[width=\linewidth]{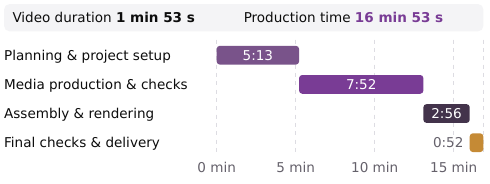}
\caption{\textbf{End-to-end production of a sample video.} The circled case in Figure~\ref{fig:production-efficiency} produced a 112.6-second video in 16 minutes and 53 seconds. The bars show consecutive stages from the initial request through final checks and delivery.}
\label{fig:execution}
\end{figure}

Figure~\ref{fig:production-efficiency} breaks down production time by skill group. Narrative dramas were the longest, with durations of 157--184 seconds, while drama-led pitches had a median duration of 103.2 seconds and a median production time of 18.6 minutes. Figure~\ref{fig:execution} details the production timeline of the 112.6-second science explainer highlighted in Figure~\ref{fig:production-efficiency}.

%% file: sections/related.tex
\section{Related Work}
\label{sec:related}

AdMuse Video intersects research on agentic and code-driven production, advertising video generation, reference-guided replication, and video evaluation, while distinguishing itself through reusable marketing knowledge and an editable, training-free production pipeline.

\subsection{Agentic video production}
Prior work explores natural-language video editing, multi-agent orchestration (VideoAgent~\citep{zhou2026videoagent}), and traceable editing workflows (Crayotter~\citep{yan2026crayotter}), while WeVisCut~\citep{mu2026weviscut} trains task-specific policies from executable editing trajectories. Training-based methods requires dedicated data, and does not automatically benefit from advances in foundation models. In contrast, training-free systems such as HyperFrames~\citep{heygenhyperframes} leverage general-purpose agents to reconstruct editable video compositions, while VibeVideoAgent~\citep{zheng2026vibevideoagent} explores code-driven production with perceptual feedback. Unlike general or policy-trained video agents, AdMuse Video externalizes domain expertise into reusable marketing skills and editable samples, enabling general-purpose agents to benefit directly from frontier model improvements.

\subsection{Video editing and replication}
Early computational editing methods focused on assembling or adapting existing footage—matching clips to voiceovers~\citep{truong2016quickcut,huber2019bscript}, themed text~\citep{wang2019writeavideo}, or reference editing styles~\citep{frey2021editingtransfer}—rather than generating new campaign assets or structuring full multi-shot advertisements. While diffusion-based generative video editing models, such as VACE~\citep{jiang2025vace} enable unified video generation and editing at the clip level, but lack end-to-end production orchestration for complete multi-shot advertisements. Meanwhile, recent reverse-engineering tools recover production structure from finished videos: ReaVideo~\citep{reavideo} identifies per-shot production methods, while OpenMotion~\citep{openmotion} reconstructs editable motion designs using brand-specific assets. AdMuse-Replica focuses on cross-product creative transfer through component-wise reconstruction, incorporating reconstructed projects into the marketing asset library as reusable samples to inform future campaigns.

\subsection{Video Generation Benchmarks}
Existing video generation benchmarks~\citep{huang2024vbench,zheng2025vbench2,he2025videoscore2} primarily assess generated clips, focusing on synthesis quality, physical faithfulness, and prompt alignment. In contrast, our rubric evaluates complete advertising videos rather than isolated clips, covering visual quality and design, selling-point communication, pacing, and audio-visual synchronization. Complementary to advertisement generation benchmarks such as AdCreation-Bench~\citep{li2026adproducer} and AdSpark-Bench~\citep{yang2026adspark}, AdMuse-Replica further benchmarks creative-structure transfer across advertisements.

%% file: sections/conclusion.tex
\section{Conclusion}
\label{sec:conclusion}

AdMuse Video combines reusable marketing skills with a declarative canvas to turn product briefs into playable ads and editable projects for subsequent revisions. In a paired comparison with Pi Agent, it delivered all 140 ads, reduced median time to first video delivery from 37.4 to 14.5 minutes, and earned higher blind ratings on all five quality dimensions. It was faster on 126 of 130 timed pairs with two playable outputs, and its largest rating gain was in pacing and engagement (+0.48 points). Reference-guided replication adds editable examples to the asset library. On AdMuse-Replica, it received 59.2\% of valid first-choice votes among three systems and 62.3\% of votes in the head-to-head comparison.

%% file: sections/appendix.tex
\section{Automated Quality Check Statistics}
\label{sec:reliability}

To verify the effectiveness of the proposed automated quality check, we analyze recorded reports from the automated checks described in Section~\ref{sec:checks}. Among a sample of 7,179 sessions, reference configuration issues were the most common (30.4\% of sessions with reports), followed by unsupported generation durations (25.6\%) and text collisions (18.7\%).

\begin{table}[H]
\centering\footnotesize
\caption{Share of sessions with recorded validation reports in which each issue was detected. Categories can overlap.}
\label{tab:findings}
\begin{tabular}{@{}lr@{\hspace{22pt}}lr@{}}
\toprule
Detected issue & Share & Detected issue & Share \\
\midrule
Unsupported generation duration & 25.6\% & Missing asset / font & 13.1\% \\
Text collision & 18.7\% & Subtitle constraint violations & 11.3\% \\
Off-screen element & 5.7\% & Character--shot assignment issues & 9.4\% \\
Invalid visual effect specification & 3.4\% & Speech exceeds cut duration & 2.8\% \\
Overlay visible too briefly & 4.2\% & B-roll timing issues & 1.7\% \\
Missing speech timing anchor & 2.3\% & Speech density / silence & 0.8\% \\
Line too wide / unexpected wrap & 1.7\% & Other blocking findings & 5.6\% \\
Reference configuration issues & 30.4\% & Other warnings & 13.9\% \\
Prompt constraints & 18.3\% & & \\
\bottomrule
\end{tabular}
\end{table}

\section{Finished-ad quality assessment}
\label{sec:ad-quality-rubric}

\textbf{Inputs and scoring.} We use Gemini 4 Hydrogen to evaluate each anonymized ad independently. It receives the complete video and audio, the advertising brief, product references and speech transcripts with sentence and word timestamps. The judge bases its assessment on the viewing and listening experience and uses the supporting material to check speech timing, product appearance and claims.

\textbf{Rubric.} The judge rates five dimensions independently.
\begin{itemize}
  \setlength{\itemsep}{0pt}
  \item \textbf{Visual quality.} Image clarity, stability, realism, character and product consistency, and fidelity to the product reference.
  \item \textbf{Visual design.} Legibility on a vertical mobile screen, visual hierarchy, typography, captions, transitions and effects appropriate to the ad format.
  \item \textbf{Advertising content.} Relevance to the audience, clarity and credibility of selling points, coherence of the pitch, supporting visuals and the closing call to action.
  \item \textbf{Pacing and engagement.} The opening three seconds with and without sound, the rate of visual and narrative change, speech pauses and time allotted to key information.
  \item \textbf{Audio and synchronization.} Speech clarity and delivery, continuity, lip sync, caption timing, and the balance and timing of music and sound effects.
\end{itemize}

\textbf{Scale and aggregation.} A score of 1 indicates severe issues that impair viewing or communication, 2 indicates substantial revision is needed, 3 indicates a basically usable ad, 4 indicates good production quality, and 5 indicates a polished ad at the standard of high-quality feed advertising. The judge explains each score and gives timestamps for specific issues where possible. Table~\ref{tab:naive-agent} uses pairs with valid scores on both sides for each dimension (130 pairs for each of the first four dimensions and 124 for audio and synchronization). Overall quality averages the five dimensions over the 124 complete pairs.

\section{Qualitative comparison of replication methods}
\label{sec:replica-cases}

\begin{figure}[p]
\centering
\includegraphics[width=\linewidth]{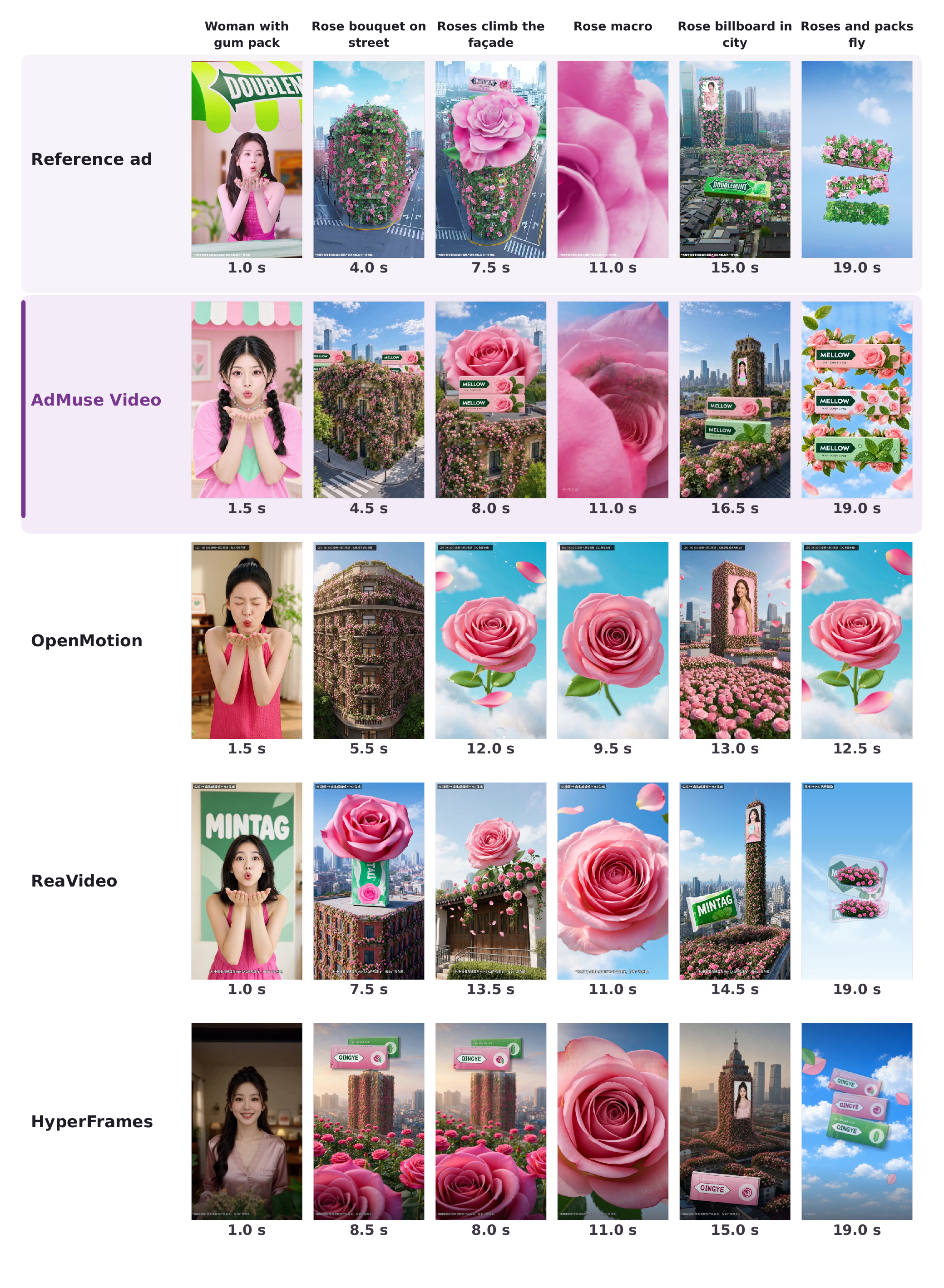}
\caption{ Rows from top to bottom: reference ad, AdMuse Video, OpenMotion, ReaVideo and HyperFrames. Columns pair corresponding shots; the time below each frame is its position in that video.}
\label{fig:replica-case-123}
\end{figure}

\begin{figure}[p]
\centering
\includegraphics[width=\linewidth]{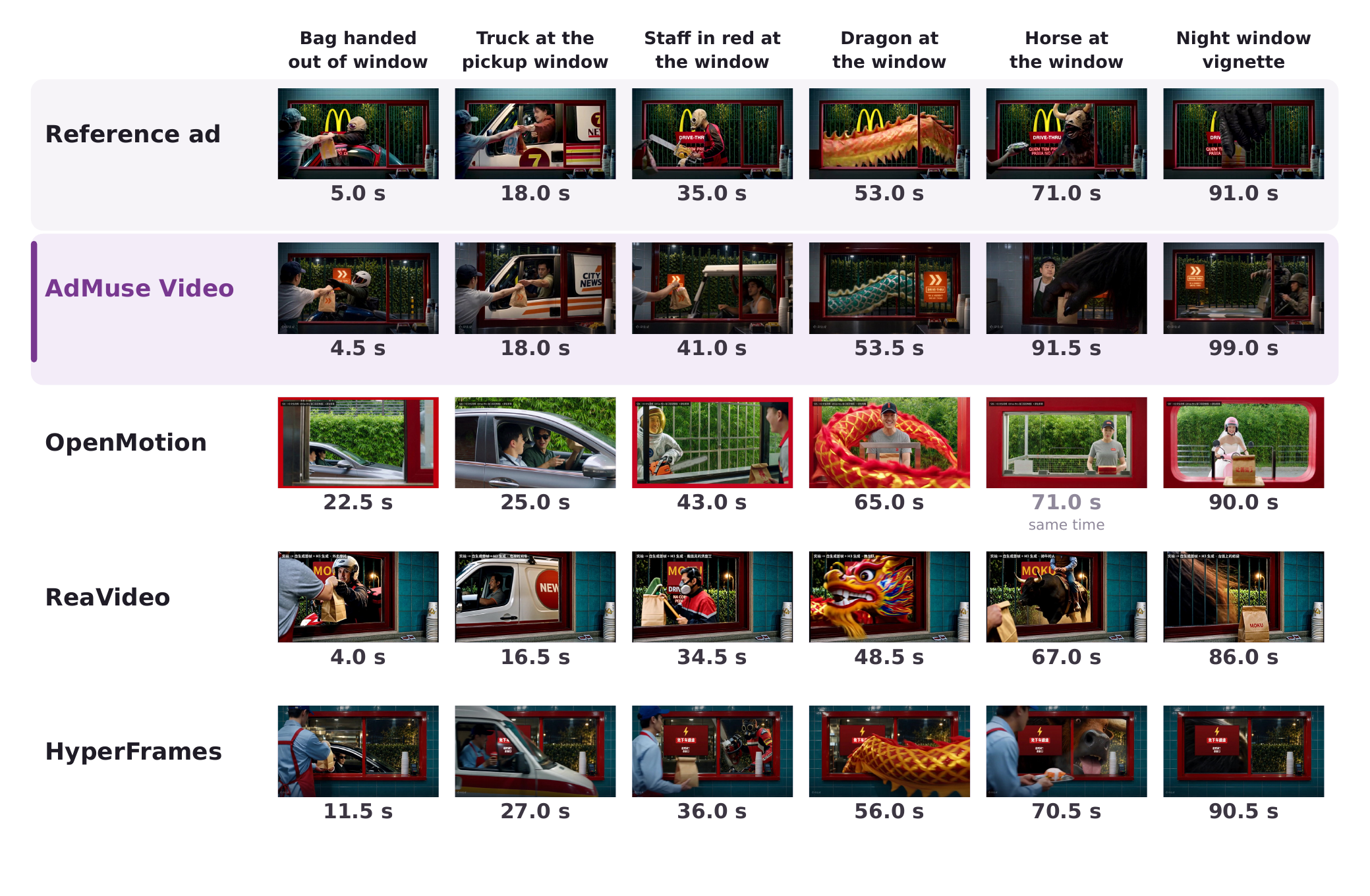}
\caption{Rows from top to bottom: reference ad, AdMuse Video, OpenMotion, ReaVideo and HyperFrames. Columns pair corresponding shots; the time below each frame is its position in that video.}
\label{fig:replica-case-155}
\end{figure}

\begin{figure}[p]
\centering
\includegraphics[width=\linewidth]{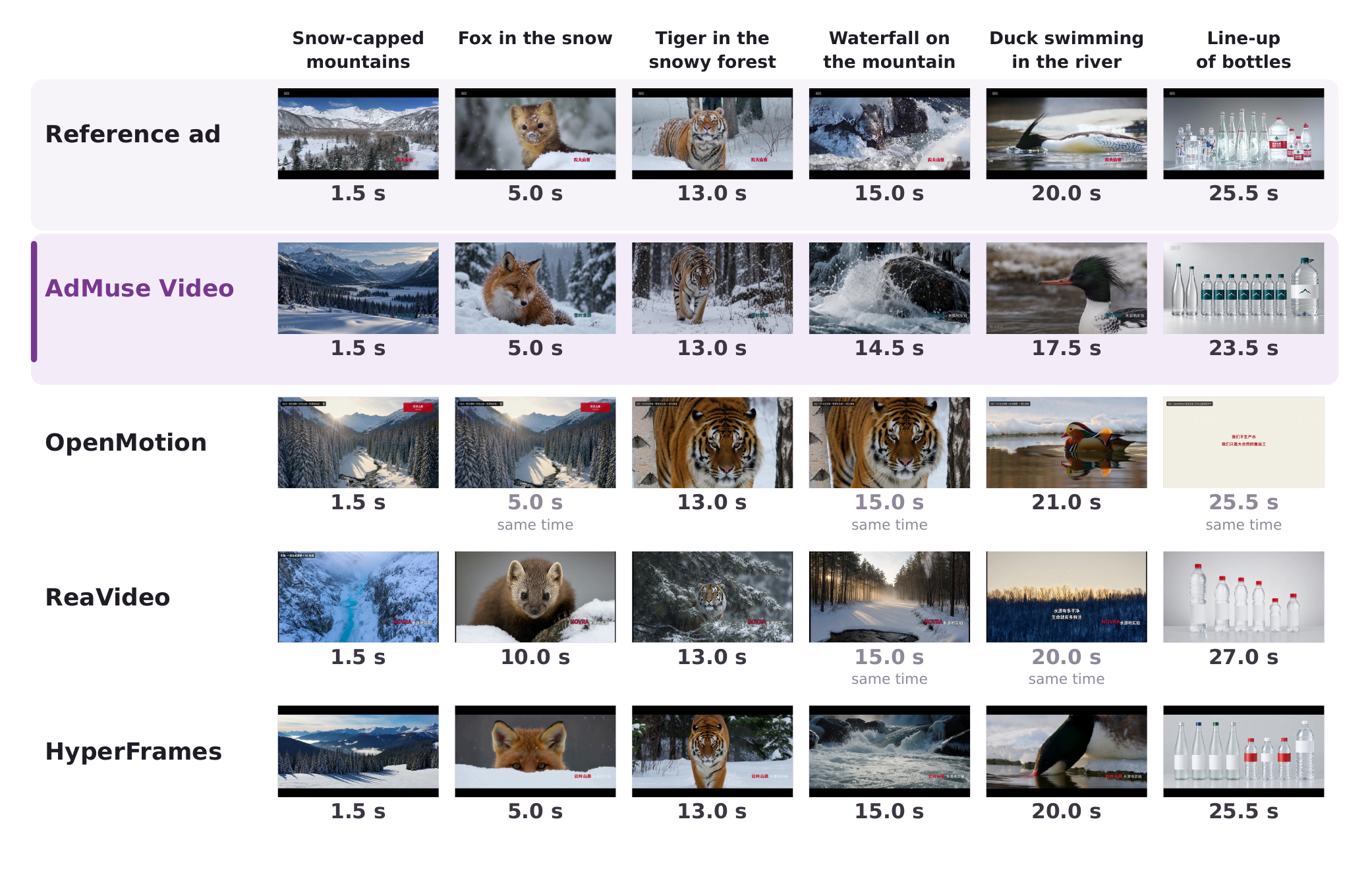}
\caption{Rows from top to bottom: reference ad, AdMuse Video, OpenMotion, ReaVideo and HyperFrames. Columns pair corresponding shots; the time below each frame is its position in that video.}
\label{fig:replica-case-172}
\end{figure}

Figures~\ref{fig:replica-case-123}--\ref{fig:replica-case-172} show three reference ads from AdMuse-Replica together with replicas produced by AdMuse Video and by existing methods. In each figure, the top row is the reference ad and the rows below show AdMuse Video, OpenMotion, ReaVideo and HyperFrames. Columns pair corresponding shots across methods, and the timestamp printed below each frame is its position in that video, so both visual choices and cut timing can be compared directly.

